\documentclass[10pt,letterpaper,twocolumn]{article}
\usepackage[letterpaper,left=0.76in,right=0.76in,top=0.78in,bottom=0.88in,footskip=28pt]{geometry}
\usepackage[T1]{fontenc}
\usepackage{newtxtext}
\usepackage{amsmath}
\usepackage{newtxmath}
\usepackage{microtype}
\usepackage{graphicx,booktabs}
\usepackage{epstopdf-base}
\usepackage{xurl}
\usepackage{balance}
\makeatletter
\renewcommand{\subsection}{\@startsection{subsection}{2}{0pt}%
  {-3.0ex plus -1ex minus -.2ex}{1.3ex plus .2ex}%
  {\normalfont\fontsize{11}{13}\selectfont\bfseries\raggedright\hyphenpenalty=10000}}
\makeatother
\usepackage[font=small,labelfont=bf,labelsep=period,skip=5pt]{caption}
\usepackage{xcolor}
\definecolor{crossref}{RGB}{24,74,120}
\usepackage{hyperref}
\hypersetup{
  pdftitle={Stratified Pixel Supervision for Adapting Pretrained Semantic Segmentation Models},
  pdfauthor={Yi Liu, Delin Qu, Taofei Jiang, Jing Jin, Jie Liu},
  pdflang={en-US},
  colorlinks=true,allcolors=crossref,
  bookmarksnumbered=true,bookmarksopen=true,bookmarksopenlevel=1
}
\usepackage{bookmark}
\usepackage{tabularx}
\renewcommand{\arraystretch}{1.08}
\title{Stratified Pixel Supervision for Adapting\\Pretrained Semantic Segmentation Models}
\author{Yi Liu\textsuperscript{1,*}\qquad Delin Qu\textsuperscript{2}\qquad Taofei Jiang\textsuperscript{1}\qquad Jing Jin\textsuperscript{1,2}\qquad Jie Liu\textsuperscript{1,3}\\[4pt]
  \small\textsuperscript{1}Zhengzhou Advanced Research Institute of Harbin Institute of Technology, Zhengzhou, China\\
\small\textsuperscript{2}Department of Control Science and Engineering, Harbin Institute of Technology, Harbin, China\\
\small\textsuperscript{3}Institute of Artificial Intelligence, Harbin Institute of Technology, Harbin, China\\[2pt]
  \small\textsuperscript{*}Corresponding author\enspace\href{mailto:liuyi@hitzri.cn}{liuyi@hitzri.cn}}

\date{}
\makeatletter
\renewcommand{\@maketitle}{%
  \begin{center}
    {\fontsize{19}{22}\selectfont\bfseries\@title\par}
    \vskip 13pt
    {\large\begin{tabular}[t]{@{}c@{}}\@author\end{tabular}\par}
  \end{center}
  \vskip 1pt
  \hrule height 0.45pt
  \vskip 9pt
}
\makeatother
\begin{document}
\maketitle
\begin{abstract}
\noindent
A pretrained segmentation model can assign several different incorrect labels to pixels of the same class. When only a small sample of pixels contributes to the loss, stratifying by ground-truth class alone can leave rare errors unsampled. We propose Pretrained Decision-Guided Stratified Supervision (PreDSS), which allocates samples to pairs of ground-truth and initial predicted classes. The total weight of each stratum is proportional to its area. Within each stratum, we order local groups by their initial classification margins and rotate the sampled locations across visits. To compute the loss, we add the change in scores at each sampled pixel to the mean initial scores of nearby pixels in the same stratum. We adapt the Encoder-only Mask Transformer (EoMT) on 16 fully annotated CamVid frames per run, using 256 loss terms per image. After 192 updates, mean intersection over union (mIoU) reaches 78.52\% on the validation video and 69.81\% on a held-out video, exceeding class stratification by 0.27 and 0.34 percentage points, respectively. With sample locations and weights fixed, changing the scores used in the loss improves mIoU by about 0.12 percentage points on each video.
\end{abstract}

\section{Introduction}
\label{sec:intro}
\begin{figure}[!htb]
\centering
\includegraphics[width=\linewidth]{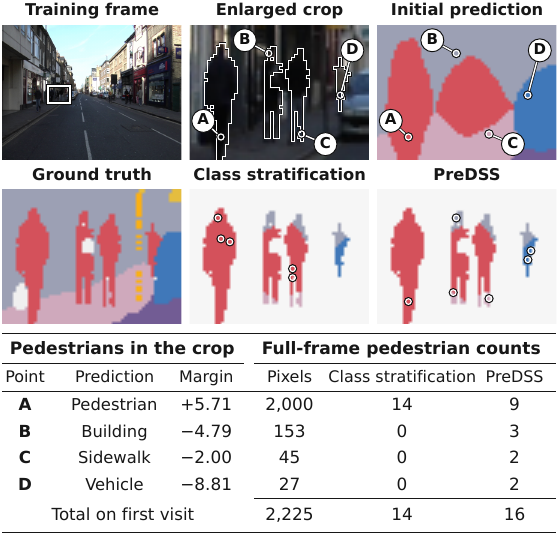}
\caption{Initial predictions and sampling within the pedestrian class. White contours outline pedestrians. Circles mark pedestrian pixels sampled in the crop on the first visit. Margins refer to points A--D, while the last three columns give counts for the full frame. We use CamVid training frame \texttt{0016E5\_06120}, EoMT, 16 temporally dispersed frames, 256 terms per image, 96 updates, and seed 1701.}
\label{fig:why}
\end{figure}

In a single street scene, a pretrained model recognizes some pedestrian pixels but labels others as building, sidewalk, or vehicle (Figure~\ref{fig:why}). Correcting each of these errors requires increasing the pedestrian score relative to a different competing class. The ground-truth label alone gives no indication of which class competes with pedestrian at each pixel.

The model correctly classifies point A in Figure~\ref{fig:why} and makes three different mistakes at B, C, and D. Of the 2,225 pedestrian pixels in the frame, 2,000 are already correct. On the first visit, all 14 pedestrian pixels sampled by stratifying on the ground-truth class come from those 2,000. Prioritizing uncertain predictions can also miss confident errors. At D, the score for vehicle exceeds that for the runner-up, building, by 5.28 and that for the true class, pedestrian, by 8.81.

We study how to allocate a fixed number of pixel loss terms when adapting a semantic segmentation model. Both query-based models such as EoMT~\cite{eomt,dinov3} and models that fuse multiscale features such as SegFormer~\cite{segformer} support this form of training. Unlike settings with only point annotations~\cite{pointsup}, we have access to dense labels. Our budget counts the terms used for score readout and loss sorting at each update. It does not measure annotation effort.

Pixel sampling exploits spatial redundancy in segmentation~\cite{pixelnet}. PointRend~\cite{pointRend} and Mask2Former~\cite{mask2former} use uncertainty sampling for mask prediction or supervision. MC-PanDA++~\cite{mcpanda} selects pseudo-label locations using teacher confidence. Yet two equally confident predictions can require the model to distinguish different pairs of classes.

Prior work uses the relationship between labels and predictions to construct contrastive samples~\cite{pixelcontrast,blindnet,cnc}. SPROD~\cite{sprod} computes prototypes for different misclassifications to detect out-of-distribution inputs. PALS~\cite{pals} builds soft targets from correct predictions of the same class. Focal Distillation~\cite{focaldistill} constrains changes to predictions that were correct before a model update. Under a fixed budget, the initial predictions can also tell us which pixels should receive separate samples.

Pretrained Decision-Guided Stratified Supervision (PreDSS) builds on stratified sampling~\cite{cochran,sgdstrat,arco}. We group pixels by the ordered pair of their ground-truth and initial predicted classes. We set the number of samples and the total weight of each stratum separately. In Figure~\ref{fig:why}, for example, the 27 pedestrian pixels classified as vehicle receive two of the 16 pedestrian samples. Their combined weight remains 27.

Even within a stratum, the scores at a sampled pixel can differ substantially from those of its neighbors. We use the local mean of the initial scores as a reference and add the change in scores at the sampled pixel. This allows unsampled pixels to influence the training signal through their initial predictions. We isolate the effect of this choice by comparing different score vectors at identical sample locations.

\begin{figure*}[!t]
\centering
\includegraphics[width=\linewidth]{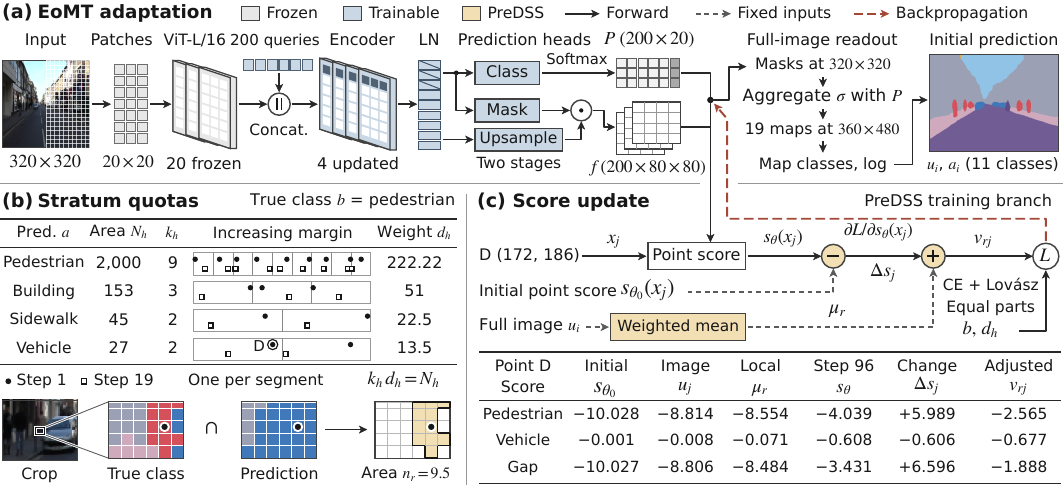}
\caption{Training with PreDSS. (a) The EoMT forward pass and the supervision branch. Only the segmentation network runs at inference. (b) Allocation of pedestrian samples in Figure~\ref{fig:why}. Vertical lines divide each stratum into intervals of equal area. (c) Point D was sampled at step 1 and evaluated again using the weights from step 96. The score difference is pedestrian minus vehicle, computed before rounding.}
\label{fig:net}
\end{figure*}

\section{Stratified supervision with PreDSS}
\label{sec:method}
The initial model processes each training image once (Figure~\ref{fig:net}). We combine its predictions with the dense labels to precompute the strata, sample locations, weights, and score offsets. Each subsequent visit to the image uses $K$ supervision terms. Several terms may share a pixel coordinate. Inference uses the original segmentation network.

\subsection{Which classes compete at a pixel?}
Consider two pedestrian pixels with predicted probabilities $(0.1,0.8,0.1)$ and $(0.1,0.1,0.8)$ for pedestrian, building, and vehicle, in that order. The two pixels have the same cross-entropy and the same gap between the two highest probabilities. Their cross-entropy gradients with respect to the softmax inputs are $(-0.9,0.8,0.1)$ and $(-0.9,0.1,0.8)$. The largest positive gradient therefore falls on a different competing class at each pixel.

Let $y_i$ denote the ground-truth class of pixel $i$. At the annotation resolution, the initial model $\theta_0$ produces scores $u_i\in\mathbb R^C$ and predicts $a_i=\arg\max_c u_{ic}$. All valid pixels with the same label--decision pair $h=(y_i,a_i)$ form a stratum. In stratum $h=(b,a)$, the model either predicts $b$ correctly ($a=b$) or misclassifies $b$ as $a$ ($a\ne b$).

A stratum can span several objects. To preserve local variation, we partition the annotation plane into a grid. The intersection of cell $g$ with stratum $(b,a)$ forms a local group $r=(g,b,a)$. Let $w_{ig}$ be the area of overlap between pixel $i$ and cell $g$, in pixel units, so that $\sum_g w_{ig}=1$. Including only positive overlaps, we define the group area $n_r$ and the local reference $\mu_r$ as
\begin{equation}
 n_r=\sum_{i\in r}w_{ig},\qquad
 \mu_r=\frac{1}{n_r}\sum_{i\in r}w_{ig}u_i .
 \label{eq:mu}
\end{equation}
Since $u_{ia}\ge u_{ic}$ for every group member and every class $c$, we have $\mu_{ra}\ge\mu_{rc}$. Thus the weighted mean preserves the shared top class, allowing ties. The margin of the true class is nonnegative in correct strata and nonpositive in misclassified strata.

\subsection{Allocating the supervision budget}
Let $N_h=\sum_{r\in h}n_r$ be the area of stratum $h$ and $H\le C^2$ the number of nonempty strata. Each term represents one stratum, so covering all strata requires at least $H$ terms. When $K\ge H>0$, we assign one term to each stratum and distribute the remaining terms in proportion to the square root of its area. The quota for stratum $h$ is
\begin{equation}
 q_h=(K-H)\frac{\sqrt{N_h}}{\sum_{h'}\sqrt{N_{h'}}},\qquad
 k_h=1+\lfloor q_h\rfloor+\delta_h .
 \label{eq:quota}
\end{equation}
We assign the remaining slots in descending order of the fractional part of $q_h$, setting $\delta_h=1$ for each recipient and zero otherwise. This gives $k_h\ge1$ and $\sum_h k_h=K$. Each term has weight $d_h=N_h/k_h$. Writing $N_{ba}$ and $N_b$ for the areas of stratum $(b,a)$ and class $b$, respectively, gives
\begin{equation}
 k_hd_h=N_h,\qquad
 \sum_{a:N_{ba}>0}k_{ba}d_{ba}=\sum_a N_{ba}=N_b.
 \label{eq:mass}
\end{equation}
In Figure~\ref{fig:net}, each pedestrian sample misclassified as vehicle represents 13.5 pixels. Each correctly classified pedestrian sample represents about 222.22 pixels. Changing the quotas leaves the total cross-entropy weight of class $b$ at $N_b/W$, where $W=\sum_b N_b$.

\subsection{Sampling by the initial classification margin}
Within each stratum, we sort groups by increasing margin $m_r=\mu_{rb}-\max_{c\ne b}\mu_{rc}$, breaking ties by cell index. Each group occupies a contiguous interval of length $n_r$ in this order along the cumulative area axis $[0,N_h)$. We divide the axis into $k_h$ equal intervals and draw one sample per interval on each visit.

Following ordered resampling and stratified random designs~\cite{ordered,lhs}, we independently draw a uniform random permutation $\pi_{h\ell}$ of $0,\ldots,T-1$ for each interval $\ell$, where $T$ is the planned number of visits. With zero-based interval and visit indices and independent uniform jitter, the draw on visit $t$ is
\begin{equation}
 z_{h\ell t}=d_h\left(\ell+\frac{\pi_{h\ell}(t)+\xi_{h\ell t}}{T}\right),
 \qquad \xi_{h\ell t}\sim U[0,1).
 \label{eq:order}
\end{equation}
After locating the group $r$ containing $z_{h\ell t}$, we sample pixel $j$ with probability $w_{jg}/n_r$ from the entire group, even when the group crosses an interval boundary.

Let $A_h(\tau)$ be the total area of groups in stratum $h$ with margin at most $\tau$, and let $\widehat A_{ht}(\tau)$ be the sum of the sampled weights for these groups on visit $t$. Then
\begin{equation}
 \left|T^{-1}\sum_{t=0}^{T-1}\widehat A_{ht}(\tau)-A_h(\tau)\right|
 \le d_h/T .
 \label{eq:bound}
\end{equation}
The groups with margin at most $\tau$ form a prefix of the ordered axis. Over $T$ visits, each subinterval of length $d_h/T$ in the partition receives exactly one draw. Only the subinterval containing the end of the prefix can contribute to the error. The bound in Eq.~\eqref{eq:bound} requires all $T$ visits.

\subsection{Local references and score updates}
Pixels in the same group share an initial decision, yet their scores can change differently during adaptation. Motivated by decompositions into historical values and increments~\cite{cvgraph}, we read the current scores $s_\theta(x_j)$ at the sampled pixel center $x_j$ and compute the scores for the loss as
\begin{equation}
 v_{rj}(\theta)=\mu_r+\big[s_\theta(x_j)-s_{\theta_0}(x_j)\big].
 \label{eq:v}
\end{equation}
With deterministic readout, $v_{rj}(\theta_0)=\mu_r$. In Figure~\ref{fig:net}, the local reference for point D gives a pedestrian-minus-vehicle score difference of $-8.484$. After 96 updates the difference at D has increased by $6.596$, leaving the difference used in the loss negative.

Define the fixed offset $\beta=\mu_r-s_{\theta_0}(x_j)$. Let $p$ and $p'$ be the softmax probabilities of $s_\theta(x_j)$ and $v_{rj}(\theta)$, respectively. The offset multiplies the probability ratio $p_b/p_c$ of the true class $b$ to a competitor $c$ by $\exp(\beta_b-\beta_c)$. A common offset across classes has no effect. With $J_j=\partial s_\theta(x_j)/\partial\theta$, the change in the unweighted cross-entropy gradient for one term at fixed parameters is
\begin{equation}
 \nabla_\theta\ell(v_{rj},b)-\nabla_\theta\ell(s_\theta(x_j),b)
 =J_j^\top(p'-p).
 \label{eq:grad}
\end{equation}
The offset changes the error signal for each class. Gradients still propagate through the Jacobian $J_j$ at the sampled pixel.

For EoMT, let $P_{qk}$ be the probability of source class $k$ for query $q$ under a softmax that includes the no-object class. Let $f_q$ denote the mask logits, $M$ the source-to-target class mapping, $\mathcal I_x$ bilinear interpolation, and $\sigma$ the sigmoid function. The point readout on CamVid is
\begin{equation}
 s_{\theta,c}(x)=\log\max_{k:M(k)=c}\sum_q P_{qk}
 \sigma\big(\mathcal I_x f_q\big).
 \label{eq:mask}
\end{equation}
We normally floor the response at $10^{-8}$ before taking the logarithm. The full-image readout first interpolates masks to the input resolution, combines them into responses for the 19 semantic classes, and then interpolates these responses to the annotation resolution. It takes the maximum response for each target class and applies the logarithm. Interpolation and nonlinear transformations generally do not commute, so $u_j$ can differ from the initial point readout. We can therefore decompose the offset in Eq.~\eqref{eq:v} as
\begin{equation}
 \mu_r-s_{\theta_0}(x_j)=
 \underbrace{u_j-s_{\theta_0}(x_j)}_{\text{readout correction}}+
 \underbrace{\mu_r-u_j}_{\text{local averaging}} .
 \label{eq:split}
\end{equation}
The first term corrects the difference between readouts at the same pixel. The second shifts each member's initial pairwise log probability ratios to the group mean. For any fixed pair of classes, the change in score difference due to local averaging has an overlap-weighted mean of zero within the group. The error at an individual pixel can increase or decrease.

\subsection{Objective and training}
Each term $l$ has weight $\omega_l=d_h$ and class probabilities $p_l=\mathrm{softmax}(v_l)$. We give equal weight to cross-entropy and an area-weighted Lov\'asz-Softmax loss~\cite{lovasz},
\begin{equation}
 \mathcal L=\tfrac12\left(-\tfrac1W\sum_l\omega_l\log p_{l b_l}
 +\tfrac1{|\mathcal C|}\sum_{c\in\mathcal C}L_c\right).
 \label{eq:loss}
\end{equation}
The set $\mathcal C$ contains the classes with positive ground-truth area in this update. For each class $c$, we sort the errors $e_l=|\mathbf 1[b_l=c]-p_{lc}|$ in descending order. Treating the first $l$ terms as misclassified, we accumulate the weighted confusion counts and denote the resulting intersection-over-union loss by $D_l$, with $D_0=0$. Then $L_c=\sum_l e_l(D_l-D_{l-1})$.

We cache the offsets in Eq.~\eqref{eq:split} and differentiate only the current scores. Suppose the parameters are fixed independently of the sampling schedule. The probability of selecting group $r$ from an interval equals the length of their overlap divided by the interval length. Weighting by the interval length and summing over intervals recovers $n_r$. The expected cross-entropy gradient thus equals the gradient of the area-weighted objective with local references. This result does not extend to the dense pixel loss, the ranking term, or a sequence of parameter updates.

\section{Experiments}
\label{sec:experiments}
We first compare sampling methods at equal numbers of supervision terms. We then hold the locations and weights fixed to test how the scores used in the loss affect segmentation.

\subsection{Data and experimental setup}
\label{sec:setup}
We evaluate PreDSS on the 11-class CamVid task~\cite{camvid,segnet}. Video 0016E5 contributes to both the training set (367 frames) and the validation set (101 frames). To test transfer to a different recording, we hold out all 171 frames of Seq05VD from the test set. We exclude the other 62 test frames because their source also appears in training. We evaluated the five methods on Seq05VD once, after fixing all 45 trained models.

\begin{table*}[!t]
\caption{EoMT on CamVid. Each mIoU (\%) averages three runs on each of three 16-frame subsets. At 192 steps, $\Delta$ gives PreDSS minus the comparator in percentage points, with a paired 95\% interval. The last two rows relax the budget and report the mean number of terms per image. Bold and underlined values mark the best and second-best results at the same budget.}
\label{tab:main}
\centering\small
\setlength{\tabcolsep}{3pt}
\begin{tabular*}{\textwidth}{@{\extracolsep{\fill}}lrrrlrl@{}}
\toprule
 & & \multicolumn{3}{c}{Validation, 0016E5 (101 frames)} & \multicolumn{2}{c}{Held out, Seq05VD (171 frames)}\\
\cmidrule(lr){3-5}\cmidrule(lr){6-7}
Method & Terms/image & 96 steps & 192 steps & $\Delta$ [95\% interval] & 192 steps & $\Delta$ [95\% interval]\\
\midrule
Class stratification & 256 & 77.70 & 78.25 & $+0.268\,[0.160,0.376]$ & 69.47 & $+0.337\,[0.251,0.426]$\\
Uncertainty sampling & 256 & 77.65 & 78.17 & $+0.345\,[0.206,0.502]$ & \textbf{69.92} & $-0.114\,[-0.381,0.058]$\\
Direct supervision & 256 & \underline{77.94} & 78.40 & $+0.123\,[0.047,0.198]$ & 69.69 & $+0.116\,[0.042,0.178]$\\
Correctness stratification & 256 & --- & \underline{78.51} & $+0.013\,[-0.035,0.055]$ & 69.76 & $+0.049\,[-0.001,0.110]$\\
PreDSS & 256 & \textbf{78.03} & \textbf{78.52} & --- & \underline{69.81} & ---\\
\midrule
One point per local group & 7,822.8 & 78.43 & 78.63 & $-0.106\,[-0.232,0.009]$ & --- & ---\\
Dense supervision & 168,045.3 & 78.35 & 78.53 & $-0.009\,[-0.165,0.134]$ & --- & ---\\
\bottomrule
\end{tabular*}
\end{table*}

We drew three random training subsets of 16 frames each (D, E, and F), covering 45 distinct frames. We also selected 16 temporally dispersed frames. We allocated slots in proportion to video length, started at the midpoint of each video, and repeatedly selected the frame farthest from those already chosen. We used eight of these frames to fit models and the other eight to select the training duration. For PreDSS, class stratification, and uncertainty sampling, mean mIoU over three seeds was higher at 192 steps than at 96. We therefore used 192 steps for all main comparisons. Including schedule selection, the experiments on D, E, and F involved 32, 32, and 30 distinct labeled frames, respectively. We selected frames before reading their labels.

We initialize EoMT from the Cityscapes weights released by LightlyTrain~\cite{lightly} and map the 19 source classes to the target classes. We resize $360\times480$ frames to $320\times320$ and use an $80\times80$ training grid. We cache the outputs of the first 20 ViT-L/16 blocks and update the last four blocks, final normalization layer, queries, and prediction heads, totaling 62.18 million trainable parameters. Each step uses one image, sampled without replacement within each epoch. AdamW uses peak learning rates of $3\times10^{-6}$ for the backbone and $3\times10^{-5}$ for the remaining parameters, weight decay of 0.01, a 5\% warmup, and polynomial decay with exponent 0.9.

All methods in Table~\ref{tab:main} use Eq.~\eqref{eq:loss}. Class stratification reserves one sample per ground-truth class present in the image and allocates the remainder in proportion to the square root of class area. It divides each class into equal intervals in raster order, samples independently within intervals, and weights each draw by its interval length. Our adaptation of PointRend~\cite{pointRend} for uncertainty sampling evaluates the gap between the two highest current log scores at $3K$ random locations. It keeps the $3K/4$ smallest gaps, adds $K/4$ random samples, and assigns equal weights. Correctness stratification replaces $a$ with $\mathbf 1[a=b]$ in both strata and local groups, then recomputes quotas, locations, and references. Direct supervision at matched locations removes only the offset in Eq.~\eqref{eq:split}.

We pool confusion matrices within each video and average IoU over classes present in the ground truth. The error correction rate is the fraction of initially incorrect pixels that become correct. The conditional negative flip rate is the fraction of initially correct pixels that become incorrect. We give equal weight to the nine runs from three subsets and three fixed optimization seeds per subset. We report 95\% percentile intervals from 5,000 paired bootstrap replicates over training subsets and 10 contiguous temporal blocks. We also repeat the analysis after merging adjacent blocks. The subsets overlap, and the intervals do not estimate variation across new videos. Dashes denote unmeasured or inapplicable entries. Sections~\ref{sup:setup} and~\ref{sup:paired} give implementation details and per-seed results.

\begin{figure*}[!t]
\centering
\includegraphics[width=\linewidth]{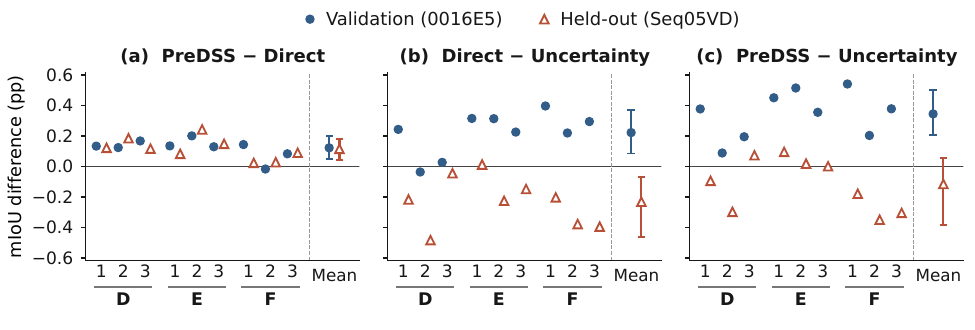}
\caption{Paired mIoU differences in percentage points (pp) for the same models on two videos. We use EoMT at $320\times320$, 16 frames, 256 terms per image, and 192 steps. D, E, and F identify training subsets. Within each subset, 1, 2, and 3 correspond to seeds 1701, 2718, and 3141. Each panel shows the mean and paired 95\% interval on the right. The panels share a vertical scale. For each run, (a) and (b) sum to (c).}
\label{fig:comparison}
\end{figure*}

\subsection{Segmentation at a fixed supervision budget}
On the CamVid validation video, PreDSS raises EoMT's mIoU from 73.84\% to 78.52\%, outperforming both class stratification and uncertainty sampling in all nine paired runs (Table~\ref{tab:main}). On the held-out video, mIoU rises from 65.41\% to 69.81\%. PreDSS remains ahead of class stratification but falls slightly below the 69.92\% of uncertainty sampling. Uncertainty sampling corrects more initial errors (44.11\% vs.\ 42.22\%) and also causes more negative flips (1.747\% vs.\ 1.683\%).

To examine why the ranking changes, we use direct supervision at matched locations as an intermediate comparison (Figure~\ref{fig:comparison}). Let $P$, $A$, and $U$ denote mIoU for PreDSS, direct supervision, and uncertainty sampling, respectively. In $P-U=(P-A)+(A-U)$, $P-A$ isolates the choice of scores used in the loss. The term $A-U$ combines differences in sampling locations, weighting, rotation across visits, and online scoring. We share the bootstrap draws of training subsets across videos and resample temporal blocks separately.

From validation to the held-out video, $P-U$ decreases by 0.460 percentage points, with an interval of $[-0.751,-0.263]$ for the change. The change in $P-A$ is only $-0.007$ points $[-0.085,0.068]$. $A-U$ falls from $+0.223$ to $-0.230$ points. It declines in all nine runs, with a mean change of $-0.453$ points $[-0.734,-0.258]$. The corresponding gap in error correction rates falls from $+0.147$ to $-0.961$ points. Most of the shift in ranking thus occurs between direct supervision and uncertainty sampling. This post hoc comparison cannot separate the effects of sample selection, weighting, and the other differences.

\subsection{Coverage and learning at matched locations}
\label{sec:coverage}
On each visit to a training image, we check whether the sample includes at least one pixel from each nonempty misclassification pair. PreDSS covers all 72,648 occurrences across the nine runs. Correctness stratification misses 32,164 occurrences (44.27\%). The missed pairs account for just 0.598\% of the cumulative valid area, and their pixels can still contribute to local averages. PreDSS exceeds correctness stratification by 0.013 and 0.049 mIoU points on the two videos, with both intervals including zero. In a post hoc analysis, we matched validation errors to misclassification pairs covering at most 0.5\% of the valid training area. PreDSS and correctness stratification corrected 31.19\% and 31.20\% of these errors, respectively.

\begin{table}[!htb]
\caption{Scores at matched locations on the CamVid validation video. EoMT uses the three random subsets, 192 steps, and 256 terms per image. The upper rows report percentages. The lower rows give paired mIoU differences in percentage points, 95\% intervals, and the number of runs with a positive difference.}
\label{tab:ablation}
\centering\small
\setlength{\tabcolsep}{2pt}
\begin{tabular*}{\linewidth}{@{\extracolsep{\fill}}lrrr@{}}
\toprule
Initial reference & mIoU & Correction & Neg.\ flip\\
\midrule
A\quad Point readout & 78.396 & 44.024 & 1.199\\
B\quad Full-image readout & \underline{78.464} & 43.017 & 1.103\\
C\quad Local mean & \textbf{78.519} & 43.360 & 1.132\\
\midrule
Comparison & Diff. & 95\% interval & Wins\\
B minus A & $+0.068$ & $[-0.001,0.144]$ & 9/9\\
C minus B & $+0.055$ & $[0.019,0.091]$ & 8/9\\
C minus A & $+0.123$ & $[0.047,0.198]$ & 8/9\\
\bottomrule
\end{tabular*}
\end{table}

\begin{figure*}[!t]
\centering
\includegraphics[width=\linewidth]{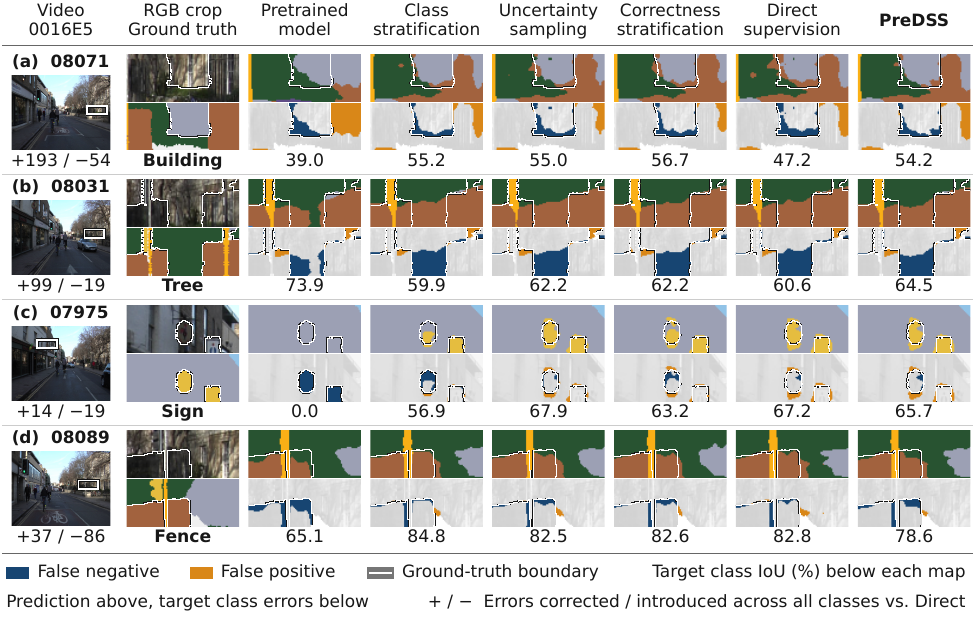}
\caption{Local predictions on the CamVid validation video. We use EoMT, subset D, seed 1701, 256 terms per image, and 192 steps. Each row shows the same $96\times40$ crop across methods, selected post hoc from connected regions of disagreement. Columns show predictions, errors for the target class, and its IoU (\%). Across all valid classes in the crop, the positive and negative counts in the first column give errors that PreDSS corrects and introduces, respectively, relative to direct supervision at the same locations.}
\label{fig:cases}
\end{figure*}

The three configurations in Table~\ref{tab:ablation} use identical images, coordinates, sample order, area weights, and learning rates at each step. Applying the readout correction in Eq.~\eqref{eq:split} lowers both the error correction rate and the conditional negative flip rate. Adding local averaging raises them by 0.343 and 0.029 percentage points, respectively. Local averaging improves mIoU by 0.081, 0.042, and 0.042 points on D, E, and F. Most of the gain comes from poles, whose IoU increases by 0.515 points. Removing this class post hoc reduces the mean gain to 0.009 points $[-0.037,0.062]$.

On the held-out video, PreDSS achieves higher mIoU than direct supervision in all nine pairs. The conditional negative flip rate falls from 1.765\% to 1.683\%, and the error correction rate falls from 43.15\% to 42.22\%. We did not evaluate the readout-only correction (B) on this video.

To examine the class error signal in Eq.~\eqref{eq:grad}, we fixed the initial model and used the 96-step schedule for the 16 temporally dispersed frames with seed 1701. For each of 24,576 terms, we took the $\ell_2$ norm of the change in the error vector, weighted the norms by area within each image, and then averaged over images. The mean norms were 0.0038 for readout correction and 0.0153 for local averaging. On the first visit to every frame, the cosine similarity of the combined loss gradients was lower for B and C than for A and B. The respective medians were 0.971 and 0.997.

In a 96-step experiment on the three random subsets, we kept each class's total quota and local groups, merged its strata, and formed new intervals by margin. This reduced mIoU from 78.035\% to 77.822\%. Keeping the original coordinates and using the sampling interval mean as the reference yielded 77.823\%. On the 16 temporally dispersed frames at 96 steps, A, B, and C achieved 78.079\%, 78.149\%, and 78.290\%, respectively. At the same locations, PALS-style soft targets~\cite{pals} from the same class yielded 77.35\% with direct supervision and 77.67\% with local references. A variant of Focal Distillation~\cite{focaldistill} reduced the conditional negative flip rate to 0.563\% and the error correction rate to 30.81\%, with 77.79\% mIoU (Section~\ref{sup:classes}).

In Figure~\ref{fig:cases}, PreDSS improves on direct supervision in the building and tree crops. Correctness stratification still gives higher IoU for buildings, and the initial model does better for trees. Direct supervision gives higher IoU than PreDSS in the sign and fence crops.

\subsection{Number of labeled frames and terms per image}
\begin{table}[!htb]
\caption{Validation mIoU (\%) as a function of the number of fully labeled frames and terms per image ($K$). We train EoMT on temporally dispersed CamVid frames for 96 steps. Class and Uncertainty denote class stratification and uncertainty sampling. Dense uses all valid pixels in the same frames.}
\label{tab:frames}
\centering\small
\setlength{\tabcolsep}{2pt}
\begin{tabular*}{\linewidth}{@{\extracolsep{\fill}}rrrrrr@{}}
\toprule
Frames & $K$ & Class & Uncertainty & PreDSS & Dense\\
\midrule
4 & 256 & 76.03 & \underline{76.11} & \textbf{76.49} & 76.29\\
8 & 256 & 77.41 & \underline{77.71} & \textbf{77.72} & 78.01\\
16 & 256 & 77.80 & \underline{77.91} & \textbf{78.29} & 78.49\\
32 & 256 & \underline{77.75} & 77.28 & \textbf{78.08} & 78.11\\
\midrule
16 & 1,024 & \underline{78.25} & 78.20 & \textbf{78.52} & 78.49\\
\bottomrule
\end{tabular*}
\end{table}

On the same 16 frames, PreDSS with 256 terms achieves 78.29\% mIoU, close to the 78.25\% obtained by class stratification with 1,024 terms (Table~\ref{tab:frames}). With 256 terms and 96 steps, increasing the number of frames from 16 to 32 halves the number of visits per frame and yields no further gain. On 16 frames over six epochs, replacing rotation with independent sampling within each interval increases the maximum prefix error from 0.167 to 0.817 interval lengths and reduces mIoU to 78.17\%.

On the three random subsets, the mIoU gap relative to dense supervision narrows from $-0.315$ percentage points at 96 steps to $-0.009$ at 192 steps. The lower bounds of the two block-based intervals at 192 steps are $-0.165$ and $-0.152$ points. PreDSS therefore fails the prespecified noninferiority criterion, which requires both lower bounds and the mean difference for each seed to exceed $-0.10$ points.

\subsection{Transfer across architectures and datasets}
\begin{table}[!htb]
\caption{Mean IoU (\%) with 256 terms per image. The top two rows use subset D, $320\times320$ input, and 192 steps. The remaining rows use 96 steps, with 16 temporally dispersed frames for CamVid and $512\times512$ input for SegFormer-B5 (B5). Direct uses the same locations and weights as PreDSS.}
\label{tab:transfer}
\centering\small
\setlength{\tabcolsep}{2pt}
\begin{tabular*}{\linewidth}{@{\extracolsep{\fill}}llrrrr@{}}
\toprule
Model & Dataset & Class & Uncertainty & Direct & PreDSS\\
\midrule
EoMT & CamVid & 78.35 & 78.43 & \underline{78.50} & \textbf{78.65}\\
B5 & CamVid & 71.35 & 70.87 & \underline{71.41} & \textbf{71.51}\\
\midrule
EoMT & CamVid & 77.80 & 77.91 & \underline{78.08} & \textbf{78.29}\\
EoMT & KITTI & 65.70 & --- & \underline{65.80} & \textbf{65.97}\\
EoMT & A2D2 & \underline{74.87} & --- & --- & \textbf{75.15}\\
B5 & CamVid & 74.82 & --- & \underline{74.90} & \textbf{74.92}\\
\bottomrule
\end{tabular*}
\end{table}

To test how the method depends on the architecture, we adapt SegFormer-B5 on subset D with the same schedule (Table~\ref{tab:transfer}). We use NVIDIA's Cityscapes weights and the original image processor to resize the input to $1024\times1024$, then downsample it to $320\times320$. We sample the decoder score maps by bilinear interpolation and merge source classes. We update all 84.61 million parameters at twice the corresponding EoMT learning rates. We freeze the running batch normalization statistics but retain stochastic depth and dropout, so the initial scores may vary across passes.

PreDSS raises B5's mIoU from 62.01\% to 71.51\%. It improves on uncertainty sampling by 0.636 percentage points $[0.441,0.881]$, with gains for all three seeds. Relative to direct supervision, the mean gain is 0.095 points, with gains for two seeds. The error correction rate rises from 43.24\% to 43.60\%, and the conditional negative flip rate rises from 1.411\% to 1.436\%. Both rates decrease for EoMT. At $512\times512$ and 96 steps, PreDSS improves on class stratification by 0.095 points on average, with one seed losing 0.183 points.

On KITTI~\cite{kittisuite,kitti} and A2D2~\cite{a2d2}, we pool counts from two folds for each seed and compare PreDSS with class stratification. We split the 19-class KITTI task by drive, training on 14 or 15 frames per fold. The maximum numbers of nonempty strata in the two folds are 95 and 93. Resampling 29 drives and four dates gives intervals of $[0.198,0.359]$ and $[0.139,0.496]$ percentage points, respectively. A single date accounts for 130 of the 142 frames. On the seven-class A2D2 task, each fold uses four training frames from each of four dates and validates on four other dates, with 1,752 validation frames in total. Resampling eight dates and 21 sequences gives intervals of $[0.204,0.440]$ and $[0.129,0.481]$. With a larger budget, grid supervision reaches 66.29\% on KITTI and 75.20\% on A2D2. Sampling one point per local group yields 66.33\% and 75.42\%, respectively.

\subsection{Training cost and practical constraints}
Storing the schedule for $T$ visits to one image takes $O(TKC)$ space. Sorting the errors for all classes takes $O(CK\log K)$ comparisons per update. Each main run uses 49,152 supervision terms, just 0.152\% of the mean count for dense supervision. The backbone and mask predictor still process the entire image.

\begin{table}[!htb]
\caption{Training time (seconds) and validation mIoU (\%) for EoMT on an RTX 5080. We use 16 temporally dispersed CamVid frames and 256 terms per image. The upper rows use 192 steps. The lower rows use checkpoints taken when setup plus updates reached 5 seconds. Total time includes one save and verification.}
\label{tab:gpu}
\centering\small
\setlength{\tabcolsep}{2pt}
\begin{tabular*}{\linewidth}{@{\extracolsep{\fill}}lrrrrr@{}}
\toprule
Method & Mean steps & Setup & Updates & Total & mIoU\\
\midrule
PreDSS & 192 & 1.67 & 10.33 & 12.41 & \textbf{78.57}\\
Uncertainty & 192 & 0.55 & 9.57 & 10.53 & \underline{78.43}\\
\midrule
PreDSS & 64 & 1.67 & 3.35 & 5.40 & \underline{78.15}\\
Uncertainty & 87.5 & 0.55 & 4.46 & 5.44 & \textbf{78.22}\\
\bottomrule
\end{tabular*}
\end{table}

The single-image FP32 timings in Table~\ref{tab:gpu} include image loading, caching frozen features, sample selection, parameter updates, and one checkpoint save and verification. We exclude shared model loading, warmup, and offline evaluation. PreDSS runs the last four blocks and prediction heads of the initial model once more per frame. Uncertainty sampling reuses the current outputs to score 768 candidates per step. Online selection takes 0.475 seconds in total on average.

Device contention interrupted seed 3141, leaving seeds 1701 and 2718 for this comparison. At 192 steps, PreDSS takes 1.88 seconds longer than uncertainty sampling and improves mIoU by 0.141 percentage points $[-0.036,0.278]$. Peak memory allocations are 2,345 and 2,348 MiB, respectively. At about 5 seconds including setup, both methods reach 78\% mIoU, with PreDSS trailing by 0.068 points. We did not measure the earliest time at which either method reached this threshold.

In a separate 96-step timing experiment with three seeds, PreDSS takes 4.84 seconds and dense supervision takes 11.38 seconds. PreDSS scores 0.212 mIoU points lower. All methods use the same inference architecture. Section~\ref{sup:time} reports individual timings and cache reuse measurements.

\section{Conclusion}
PreDSS uses a segmentation model's initial predictions to select pixels from densely labeled images and construct the scores used for adaptation. Stratifying by both the ground-truth and predicted classes assigns separate samples to different errors within a class. Each stratum's total cross-entropy weight depends on its area, so sampling rare errors more often leaves their total weight unchanged.

On CamVid, PreDSS samples every type of misclassification present in the current image at every update. Its mIoU remains close to that of correctness stratification. With locations and weights fixed, adding each sampled pixel's score change to a local mean of initial scores improves EoMT's mIoU by 0.123 percentage points on the validation video and 0.116 on the held-out video. On the validation video, correcting the readout difference reduces the conditional negative flip rate. Local averaging then recovers some of the lost error corrections.

These results show that the choice of scores used in the loss affects adaptation even at identical sample locations. Relative to uncertainty sampling, PreDSS achieves higher mIoU on the validation video and slightly lower mIoU on the held-out video. Future work will examine how to allocate supervision as class confusions in the target scene change during adaptation.

\begingroup
\normalsize
\phantomsection
\pdfbookmark[1]{References}{refs}

\endgroup
\clearpage
\nobalance
\onecolumn
\linespread{1.00}\selectfont
\setlength{\intextsep}{9pt plus 2pt minus 1pt}
\setlength{\textfloatsep}{10pt plus 2pt minus 1pt}
\pdfbookmark[0]{Supplementary material}{supplement}
\setcounter{section}{0}
\setcounter{table}{0}
\setcounter{figure}{0}
\setcounter{equation}{0}
\renewcommand{\thesection}{S\arabic{section}}
\renewcommand{\thesubsection}{\thesection.\arabic{subsection}}
\renewcommand{\thetable}{S\arabic{table}}
\renewcommand{\thefigure}{S\arabic{figure}}
\renewcommand{\theequation}{S\arabic{equation}}
\renewcommand{\theHsection}{supp.\arabic{section}}
\renewcommand{\theHsubsection}{\theHsection.\arabic{subsection}}
\renewcommand{\theHtable}{supp.\arabic{table}}
\renewcommand{\theHfigure}{supp.\arabic{figure}}
\renewcommand{\theHequation}{supp.\arabic{equation}}
\newcommand{\capline}[2]{\caption{#1}\label{#2}}
\newcommand{\tstart}[1]{\centering\small\setlength{\tabcolsep}{3pt}%
  \renewcommand{\arraystretch}{1.08}%
  \begin{tabular*}{\linewidth}{@{\extracolsep{\fill}}#1@{}}\toprule}
\newcommand{\tend}{\bottomrule\end{tabular*}}

\section*{Supplementary material}
\noindent The data files and verification scripts cited below are in the separate reproducibility archive.

\section{Constructing the supervision schedule from dense annotations}
\label{sup:setup}

\subsection{Class mappings and pixel coordinates}

The 19 Cityscapes channels follow the original label IDs
$(7,8,11,12,13,17,19,20,21,22,23,24,25,26,27,28,31,32,33)$.
KITTI uses the same 19 classes. In CamVid, indices 0 through 10 denote sky, building, pole, road, sidewalk, tree, sign, fence, vehicle, pedestrian, and cyclist, respectively. In A2D2, indices 0 through 6 denote ground, building, object, nature, sky, person, and vehicle. The source channels map to the following target indices in order.
\begin{align*}
 M_\mathrm{CamVid}&=(3,4,1,1,7,2,6,6,5,5,0,9,10,8,8,8,8,10,10),\\
 M_\mathrm{A2D2}&=(0,0,1,1,1,2,2,2,3,3,4,5,5,6,6,6,6,6,6).
\end{align*}
The file \texttt{mapping.csv} specifies how we merge or ignore each of the 38 A2D2 labels. We retain pixels whose ground-truth indices lie in $[0,C)$.

For EoMT on CamVid, we divide the RGB values by 255, normalize each channel using means $(0.485,0.456,0.406)$ and standard deviations $(0.229,0.224,0.225)$, and resize the result to $320\times320$ by antialiased bilinear interpolation. For an annotation of width $W_x$ and height $W_y$, the normalized center of pixel $(x,y)$ is $(2(x+0.5)/W_x-1,2(y+0.5)/W_y-1)$. We use border padding with corner alignment disabled.

The EoMT full-image readout combines query outputs into 19 semantic class channels at the input resolution, excluding the no-object class. It then interpolates the responses to the annotation resolution. For each target class, we take the maximum over its source channels and then the logarithm. Local groups average these log scores. For the point readout, we normally apply a floor of $10^{-8}$ before taking the logarithm. If all channels are at or below this threshold, we use the smallest positive normal value of the data type as the floor. During evaluation, we first select the predicted source class and then map it to the target class. This order also resolves numerical ties in the full-image log scores.

\subsection{Training subsets and random number streams}

The file \texttt{camvid.csv} lists filenames, zero-based training indices, and temporal block assignments for all 101 validation frames. To choose the number of training steps, we fit models on frames 31, 62, 112, 163, 214, 265, 315, and 366 and compared schedules on frames 0, 61, 87, 162, 188, 239, 290, and 340. Together they form the temporally dispersed set of 16 frames. Table~\ref{tab:s-frames} lists the three random subsets. Fold indices in \texttt{kitti.csv} and \texttt{a2d2.csv} start at zero.

\begin{table}[!htb]
\capline{Training frames for the three random CamVid subsets. All methods read the training labels only after the subsets had been fixed.}{tab:s-frames}
\tstart{lrl}
Subset & Sampling seed & Training frame indices\\\midrule
D & 377831 & 41, 69, 83, 85, 117, 181, 192, 208, 236, 238, 242, 254, 291, 295, 335, 350\\
E & 477831 & 9, 45, 63, 93, 100, 110, 117, 126, 142, 147, 181, 182, 185, 221, 316, 364\\
F & 577831 & 3, 33, 96, 103, 126, 162, 171, 186, 198, 235, 244, 258, 263, 273, 340, 349\\
\tend
\end{table}

For each image, PreDSS initializes NumPy's \texttt{default\_rng} with $[1281,s,i]$, where $s$ is the optimization seed and $i$ is the frame index. We sort class pairs by initial prediction and then by ground truth. Earlier strata take priority when fractional remainders tie. We generate three $T\times K$ random matrices in sequence. Sorting each column of the first gives the permutations, the second determines positions within subintervals, and the third selects pixels within groups in proportion to area. For a partial final epoch, we set $T=\lceil\text{number of steps}/\text{number of frames}\rceil$ and use only the rows corresponding to actual visits. We clip the gradient norm at 1.

Class stratification resamples independently on each visit using $[1254,s,t+1,i]$ and weights each sample by its interval length. Uncertainty sampling uses $[1262,s,t+1,i]$ to draw $3K+K/4$ valid pixels with replacement. It retains the last $K/4$ draws unconditionally.

\subsection{Frame order and local groups}

We sort the selected frame indices in ascending order and initialize a separate \texttt{default\_rng} with seed $s$. Each epoch draws a new permutation of the sorted list from the same stream. We concatenate these permutations, truncate at the target step count, and track visits separately for each frame. In A2D2, $i$ indexes the original table from zero. The file \texttt{a2d2\_train\_index.csv} links string frame IDs to these indices. Row numbers within a fold would yield different seeds.

We enumerate the four possible pixel--cell overlaps with the horizontal axis in the outer loop and the vertical axis in the inner loop. On each axis, the starting cell precedes its neighbor. Within each combination we traverse the original image in row-major order and discard ignored pixels and zero overlaps. A stable ascending sort by $gC^2+aC+b$ preserves the order within each group. We accumulate areas and area-weighted scores in double precision and store the means in single precision before computing margins. Both group and pixel lookups use intervals closed on the left and open on the right.

\subsection{Mean cross-entropy at initialization}

Let $\alpha_i=w_{ig}/n_r$, $p_i=\mathrm{softmax}(u_i)$, and $p_r=\mathrm{softmax}(\mu_r)$. At deterministic initialization, the difference in area-weighted cross-entropy between the full-image readout (B) and the local reference (C) over a complete group is
\[
 \sum_{i\in r}\alpha_i\ell(u_i,b)-\ell(\mu_r,b)
 =\sum_{i\in r}\alpha_i\,\mathrm{KL}(p_r\Vert p_i)\ge 0 .
\]
Expanding the log normalizers cancels the linear terms because $\sum_i\alpha_i u_i=\mu_r$. In the training frame in Figure~\ref{fig:why}, mean cross-entropy fell by 0.00487 nats even though individual losses increased over 48.16\% of the area. The identity places no bound on the ranking loss or on accuracy after parameter updates. The script \texttt{gradient/check\_groups.py} recomputes the complete-group statistics. The script \texttt{verify\_math.py} in the same directory checks the sampled terms and gradient cosine similarities.

\section{Paired evaluations of the same models on two videos}
\label{sup:paired}

\subsection{Matched locations and stratification granularity}

Each row in Table~\ref{tab:s-paired} pairs methods by training subset and optimization seed. We evaluated B only on the validation video. For each remaining method, we used the same trained weights on both videos. Direct supervision retains the PreDSS sampling schedule and removes both the readout correction and local averaging. Correctness stratification replaces $a$ in the local group key with $z=\mathbf 1[a=b]$ and sorts strata by increasing $zC+b$. It recomputes quotas, group means, margins, interval boundaries, and coordinates while retaining all class scores and the same random number generation procedure.

\begin{table}[!htb]
\capline{Per-run mIoU (\%) for EoMT with $320\times320$ input, 16 training frames, 192 steps, and 256 terms per image. A denotes direct supervision at matched locations, B applies only the readout correction, and C is PreDSS. Correctness and Uncertainty denote correctness stratification and uncertainty sampling.}{tab:s-paired}
\tstart{llrrrrrrrrr}
& & \multicolumn{5}{c}{Validation video 0016E5} & \multicolumn{4}{c}{Held-out video Seq05VD}\\
\cmidrule(lr){3-7}\cmidrule(lr){8-11}
Set & Seed & C & A & B & Correctness & Uncertainty & C & A & Correctness & Uncertainty\\\midrule
D & 1701 & 78.725 & 78.591 & 78.619 & 78.689 & 78.347 & 69.670 & 69.547 & 69.689 & 69.763\\
D & 2718 & 78.552 & 78.428 & 78.505 & 78.462 & 78.463 & 69.509 & 69.324 & 69.675 & 69.806\\
D & 3141 & 78.661 & 78.493 & 78.571 & 78.679 & 78.466 & 69.783 & 69.666 & 69.590 & 69.709\\
\midrule
E & 1701 & 78.188 & 78.053 & 78.123 & 78.071 & 77.737 & 69.484 & 69.400 & 69.290 & 69.387\\
E & 2718 & 78.173 & 77.971 & 78.126 & 78.237 & 77.657 & 69.455 & 69.212 & 69.495 & 69.436\\
E & 3141 & 78.171 & 78.042 & 78.156 & 78.157 & 77.816 & 69.394 & 69.245 & 69.342 & 69.392\\
\midrule
F & 1701 & 78.856 & 78.712 & 78.750 & 78.700 & 78.315 & 70.286 & 70.262 & 70.303 & 70.464\\
F & 2718 & 78.665 & 78.681 & 78.682 & 78.740 & 78.461 & 70.367 & 70.338 & 70.288 & 70.715\\
F & 3141 & 78.678 & 78.595 & 78.641 & 78.821 & 78.300 & 70.337 & 70.246 & 70.169 & 70.640\\
\tend
\end{table}

The denominators for the error correction rate and conditional negative flip rate are the numbers of initially misclassified and correctly classified pixels, respectively. These counts were 1,046,174 and 16,109,355 in the validation video and 2,778,113 and 25,963,306 in the held-out video.

\subsection{Missed class pairs and their area}

We count a miss when a ground-truth and prediction pair corresponding to an error occurs in a frame but contributes no sampled pixel on that visit. A pixel can contribute to the local reference without being sampled. Only sampling counts as direct coverage. We call an error pair small if it accounts for a positive fraction of at most $0.5\%$ of the valid area in the training subset. At the scale of a complete run, a pair in a frame counts as missed only if it goes unsampled on all 12 visits (Table~\ref{tab:s-coverage}).

\begin{table}[!htb]
\capline{Missed error pairs per visit and over a complete training run.}{tab:s-coverage}
\tstart{lrrr}
Counting unit & Occurrences & PreDSS misses & Correctness stratification misses\\\midrule
All pairs per visit & 72,648 & 0 & 32,164\\
Small pairs per visit & 67,140 & 0 & 31,499\\
Small pairs per frame per run & 5,595 & 0 & 557\\
\tend
\end{table}

In a post hoc analysis, we matched initial validation errors to small training pairs by class pair identity. The error correction rates were 31.19\% for PreDSS and 31.20\% for correctness stratification, with a 95\% interval of $[-0.327,0.248]$ percentage points for the difference. This comparison requires no one-to-one correspondence between pixels.

\subsection{Joint paired resampling}

We divide each video into ten consecutive blocks. The first nine contain 10 frames each for validation and 17 each for the held-out video. The final block contains the remaining frames. Merging adjacent blocks gives five blocks. In each replicate, we draw three training subsets with replacement and resample temporal blocks. For each fit, we aggregate confusion matrices and event counts according to block multiplicities. We compute mIoU over classes present in the resampled ground truth, average the metrics over the three fixed optimization seeds, and weight the subset means by subset multiplicity. All methods share the resampling indices.

We report the 2.5th and 97.5th percentiles of 5,000 paired differences. For a single video, the NumPy seeds for subsets and blocks are 1236 and 1040, respectively. To estimate changes between videos, we share subset indices and use block seeds 1040 for validation and 1041 for the held-out video. Each replicate contributes a difference of paired differences. Each video represents a single acquisition source.

For C minus B, the mean validation mIoU differences by seed were 0.092, 0.025, and 0.048 percentage points. The five-block interval was $[0.016,0.095]$ points. Across the nine fits, C corrected 32,272 more errors and introduced 42,091 more negative flips, for a pixel accuracy difference of $-0.006$ points. We did not train a fourth variant with the local averaging offset alone.

\section{Variation across classes and architectures}
\label{sup:classes}

\begin{figure}[!htb]
\centering
\includegraphics[width=0.93\linewidth]{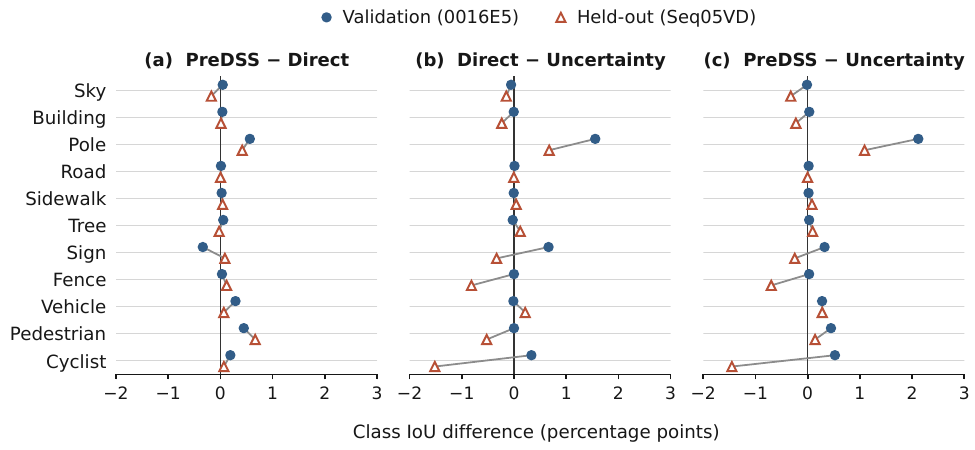}
\caption{Per-class IoU differences averaged over the nine paired runs in Table~\ref{tab:s-paired}. Each segment connects the two videos for a single class. Vertical lines mark zero difference.}
\label{fig:s-class}
\end{figure}

\subsection{Class contributions to the change in ranking}

Relative to uncertainty sampling, PreDSS improved pole IoU by 2.119 percentage points on the validation video and 1.090 on the held-out video. The difference for cyclists fell from $+0.523$ to $-1.452$ points (Figure~\ref{fig:s-class}). In the comparison of direct supervision with uncertainty sampling, cyclist, sign, pole, and fence contributed $-0.168$, $-0.090$, $-0.080$, and $-0.074$ points, respectively, to the change in the mIoU gap between videos. Each contribution equals the change in the class-specific IoU gap divided by 11. The change remained negative when we omitted any one class. On the held-out video alone, removing cyclists brought the mean difference between PreDSS and uncertainty sampling to $+0.019$ points.

\subsection{Architectures trained on the same frames}

We initialized SegFormer-B5 from \nolinkurl{nvidia/segformer-b5-finetuned-cityscapes-1024-1024} (revision prefix \texttt{2c6f153e4c23}). After preprocessing, we resized the input to $320\times320$ using antialiased bilinear interpolation and kept the running batch normalization statistics fixed. The peak learning rates were $6\times10^{-6}$ for the backbone and $6\times10^{-5}$ for the decoder. We clipped the gradient norm at 1. We read the 19 class scores at original image coordinates and took the maximum over source classes mapped to each target class.

\begin{table}[!htb]
\capline{Validation mIoU differences in percentage points, computed as PreDSS minus each comparison method. Both architectures used the same 16 frames in subset D, $320\times320$ input, 192 training steps, and the same temporal blocks for the 95\% intervals.}{tab:s-networks}
\tstart{llrrrrr}
Model & Comparison method & 1701 & 2718 & 3141 & 10 blocks & 5 blocks\\\midrule
EoMT & Class stratification & $+0.316$ & $+0.176$ & $+0.407$ & $[0.240,0.373]$ & $[0.243,0.391]$\\
& Uncertainty sampling & $+0.378$ & $+0.089$ & $+0.195$ & $[0.132,0.299]$ & $[0.108,0.321]$\\
& Direct supervision & $+0.134$ & $+0.124$ & $+0.168$ & $[0.088,0.206]$ & $[0.087,0.206]$\\
\midrule
B5 & Class stratification & $+0.243$ & $+0.203$ & $+0.032$ & $[0.033,0.294]$ & $[0.029,0.269]$\\
& Uncertainty sampling & $+0.771$ & $+0.899$ & $+0.238$ & $[0.441,0.881]$ & $[0.462,0.909]$\\
& Direct supervision & $-0.005$ & $+0.065$ & $+0.226$ & $[0.033,0.173]$ & $[0.062,0.140]$\\
\tend
\end{table}

The architectures in Table~\ref{tab:s-networks} differ in preprocessing, trainable parameters, and initial weights. The EoMT results for subset D use the same models as Table~\ref{tab:s-paired}.

\subsection{Distillation at matched locations}

For the distillation comparisons in Section~\ref{sec:coverage}, we trained for 96 steps on the 16 temporally dispersed frames with 256 terms per image. The two same-class distillation variants obtain current probabilities from either the direct readout or the local reference construction. For each sampled point, candidates are correctly classified sampled points in the same image with the same ground-truth class. Applying a softmax to dot products of their sigmoid query-mask vectors with the point's vector gives the weights for averaging candidate distributions. We stop gradients through the resulting distribution $q$ and use the uniform distribution $u$ when the candidate set is empty. At step $j=0,\ldots,95$, the cross-entropy target is $0.8\,\mathbf e_b+0.2[(j/96)q+(1-j/96)u]$. The ranking loss retains hard labels.

For distillation on initially correct pixels, we add a KL divergence term with coefficient 1 to the PreDSS loss. At each initially correct sample, the teacher uses the pretrained model's full-image distribution. The student adds the change in the point readout to the initial full-image scores at that pixel. The temperature is 1. We weight each divergence by area and normalize by the total area of all sampled terms.

The independent resampling control retains the local reference and margin ordering. It replaces the rotation through subintervals with a fresh uniform draw from each interval on each visit.

\section{Training time and cache reuse}
\label{sup:time}

\subsection{Online scoring and precomputation on the same device}

We used an RTX 5080 with FP32 and one image per step. We saved checkpoints every 48 steps and when preparation plus update time reached 3, 5, and 7 seconds. Two optimization seeds per method yielded four runs and 20 evaluated checkpoints. Device contention interrupted the third seed. Total training time includes one save and verification. Wall time also includes additional checkpoints, device polling, and deliberate waits. We evaluated all selected checkpoints offline.

\begin{table}[!htb]
\capline{Individual runs at 192 steps. Times are in seconds. Online scoring and selection are included in the update time. The last column reports validation mIoU (\%).}{tab:s-time}
\tstart{llrrrrrrr}
Method & Seed & Setup & Updates & Selection & Save & Total & Wall time & mIoU\\\midrule
PreDSS & 1701 & 1.752 & 10.994 & $<0.001$ & 0.409 & 13.155 & 68.188 & 78.597\\
Uncertainty sampling & 1701 & 0.576 & 9.112 & 0.560 & 0.409 & 10.097 & 39.516 & 78.346\\
PreDSS & 2718 & 1.589 & 9.662 & $<0.001$ & 0.417 & 11.668 & 60.861 & 78.547\\
Uncertainty sampling & 2718 & 0.531 & 10.035 & 0.391 & 0.404 & 10.971 & 48.243 & 78.516\\
\tend
\end{table}

PreDSS builds its sampling schedule during setup. Table~\ref{tab:s-time} counts only online selection during updates. For seeds 1701 and 2718, setup took 1.18 and 1.06 seconds longer than for uncertainty sampling, respectively. The differences in update time were $+1.88$ and $-0.37$ seconds.

When setup plus update time reached 5 seconds, PreDSS had completed 60 and 68 steps, compared with 89 and 86 for uncertainty sampling. The ten-block interval for the mean mIoU difference was $[-0.324,0.135]$ percentage points. Both methods reached 78\% mIoU at these checkpoints for both seeds. Including one save, mean times were 5.397 and 5.445 seconds, respectively. Some earlier checkpoints for seed 2718 went unevaluated, so the observed times give only upper bounds on time to threshold.

\subsection{Resource use in separate 96-step runs}

\begin{table}[!htb]
\capline{Means over three optimization seeds with independent setup for each run. We loaded and warmed up the model before timing. The first two numeric columns compare the original and optimized PreDSS implementations.}{tab:s-resources}
\tstart{lrrrr}
Measure & Original & Optimized & Class stratification & All pixels\\\midrule
Setup (s) & 2.937 & 1.198 & 0.520 & 0.454\\
Training (s) & 3.675 & 3.325 & 3.881 & 10.571\\
Save and verification (s) & 0.336 & 0.319 & 0.330 & 0.352\\
Total from reading to saving (s) & 6.950 & 4.844 & 4.732 & 11.378\\
Wall time with waits and polling (s) & 17.917 & 13.843 & 18.851 & 32.132\\
Peak allocated training memory (MiB) & 2,343 & 2,342 & 2,345 & 2,573\\
Peak reserved memory (MiB) & 2,457 & 2,448 & 2,512 & 2,695\\
Inference per frame (ms) & 29.28 & 32.73 & 34.32 & 34.63\\
Validation mIoU (\%) & 78.282 & 78.282 & 77.804 & 78.494\\
\tend
\end{table}

With PyTorch 2.8.0 and CUDA 12.8, loading and verification took 4.09 seconds and the first forward pass took 0.74 seconds. Totals in Table~\ref{tab:s-resources} include transitions between stages. We timed inference from in-memory RGB to a full-resolution class map over 101 frames and three seeds. All configurations share the same inference network. Run order and device load affect latency.

All methods use the same check for finite scores on a coarse grid with gradients disabled. Dense supervision computes cross-entropy and Lov\'asz losses on valid pixels, forming full-resolution one-hot labels at each step. Sampling uses area weights and point scores. The timing differences include all these operations as well as sorting.

\subsection{Cached data and conditions for reuse}

Precomputing pixel--cell overlaps, reusing initial predictions, and stably sorting by cell, prediction, and label to identify groups cut mean setup time by 59.2\%. We also cached frozen features, initial query outputs, and static groups across seeds, rebuilding only rotations, coordinates, and offsets. Three runs including setup took 13.00 seconds for PreDSS and 12.26 for class stratification. Setup after the first run averaged 0.119 and 0.032 seconds, respectively. The PreDSS cache used 60.30 MiB on the host and 103.68 MiB on the GPU. Table~\ref{tab:s-resources} reports peaks for independent runs only.

Optimization preserved the coordinates, labels, weights, and offsets of all $2\times16\times3\times6\times256=147{,}456$ terms. For each seed, we compared the two PreDSS implementations and tested cache reuse against independent setup for both samplers. Over nine pairs of runs, final parameters differed by at most $1.91\times10^{-6}$ in absolute value. Of 17,155,529 valid pixels per pair, predictions agreed everywhere in seven pairs and differed at one pixel in each of the other two. All absolute mIoU differences were below 0.00001 percentage points. Timing repeats used the same seeds.

\end{document}